\documentclass[10pt,a4paper,journal,conference]{IEEEtran}

\usepackage[T1]{fontenc}
\usepackage{graphicx}
\usepackage{amsmath,amssymb}
\usepackage{booktabs}
\usepackage{multirow}
\usepackage{tabularx}
\usepackage{url}
\usepackage{xcolor}
\usepackage{tikz}
\usetikzlibrary{arrows.meta,positioning,fit,calc,backgrounds}
\usepackage{cite}
\usepackage{hyperref}
\usepackage[margin=2cm, top=3cm, bottom=2cm]{geometry}
\usepackage[none]{hyphenat}

\definecolor{paperlink}{HTML}{0080AC}
\hypersetup{
    colorlinks=true,
    allcolors=paperlink
}

\makeatletter
\def\fps@figure{!t}
\def\fps@table{!t}
\makeatother

\newcommand{\framework}{VAST}

\title{View-aware Semi-supervised Multi-task Learning Framework for Fetal Cardiac Ultrasound}
\author{
\IEEEauthorblockN{
Qiujin Wang\textsuperscript{1},
Wenzheng Huang\textsuperscript{1},
Jiachen Yuan\textsuperscript{1},
Zhennong Chen\textsuperscript{1},
Silvia Spinato\textsuperscript{2},\\
and Netzahualcoyotl Hernandez-Cruz\textsuperscript{1,*}
} \\[2pt]\\
\IEEEauthorblockA{\fontsize{9}{11}\selectfont
\textsuperscript{1}Academy \textcolor{black}{of} Artificial Intelligence and Advanced Technology,\\
Xi'an Jiaotong-Liverpool University, Suzhou, China\\
\textsuperscript{2}Department of Obstetrics and Gynecology, University Medical Center Groningen,\\
Groningen, The Netherlands\\[2pt]
Email: \textcolor{black}{Qiujin.Wang23@student.xjtlu.edu.cn (Q.W.); Wenzheng.Huang23@student.xjtlu.edu.cn (W.H.);}\\
\textcolor{black}{Jiachen.Yuan23@student.xjtlu.edu.cn (J.Y.); Zhennong.Chen@xjtlu.edu.cn (Z.C.);}\\
\textcolor{black}{s.spinnato@umcg.nl (S.S.); }N.HernandezCruz@xjtlu.edu.cn (N.H.-C.)\\
*Corresponding author
}
}
\begin{document}

\maketitle

\begin{abstract}
Fetal cardiac ultrasound interpretation is particularly challenging for semi-supervised learning due to small, low-contrast structures, substantial variation in fetal pose, acoustic shadowing, and the scarcity of labeled data. We present a View-Aware Semi-supervised Multi-Task (\framework) framework for fetal cardiac ultrasound segmentation and classification. \framework{} consists of three components: view-conditioned anatomical masking (C1), semi-supervised consistency learning (C2), and parameter-efficient encoder adaptation (C3). C1 uses conditional binary masking to restrict the prediction losses, reducing anatomically implausible pseudo-labels. \textcolor{black}{C2 uses confident predictions from weakly augmented images as pseudo-labels for strongly augmented images. C3 applies low-rank adaptation (LoRA) to the query and value projections of the shifted-window (Swin) U-Net Transformer (UNETR) encoder.} We evaluated \framework{} on an internal split of the Fetus dataset and performed qualitative external assessment on \textcolor{black}{Congenital Anomaly Recognition with Diagnostic Images and Unified Medical Records (CARDIUM)}. In a three-seed progressive ablation, complete \framework{} achieved mean \textcolor{black}{Dice similarity coefficient (DSC), normalized surface Dice (NSD), and macro-averaged F1 score (Macro-F1)} values of 79.59\%, 57.16\%, and 0.3598, compared with 70.88\%, 49.49\%, and 0.1993 for the supervised baseline. \textcolor{black}{Training-time view masking yielded the largest segmentation gain. The full model achieved the highest mean Macro-F1.} LoRA did not provide an additional mean-metric gain in this progressive setting. These findings characterize the segmentation-classification trade-offs of view-aware joint learning on the internal validation split.
\end{abstract}

\renewcommand{\IEEEkeywordsname}{Keywords}

\section{Introduction}
\begingroup\renewcommand{\thefootnote}{}\footnotetext{Manuscript received xx xx, 202x; revised xx xx, 202x; accepted xx xx, 202x.}\endgroup%
Fetal congenital heart disease (CHD) screening depends on the acquisition and interpretation of standard cardiac ultrasound views, such as the Four-Chamber (4CH), Left Ventricular Outflow Tract (LVOT), Right Ventricular Outflow Tract (RVOT), and \textcolor{black}{three-vessel-and-trachea (3VT)} views~\cite{carvalho2023isuog,hernandezcruz2025scoping,DALBERTI2025103250}. Automated analysis is challenging because fetal cardiac structures are small, low-contrast, and affected by fetal motion, acoustic shadowing, and variable imaging conditions~\cite{yuan2026dcsmamba}. In clinical practice, prenatal diagnosis of CHDs is based on the sequential interpretation of multiple standardized cardiac views rather than on a single image. While some abnormalities may already be suspected from an isolated plane, many complex CHDs require integration of complementary information from the four-chamber, outflow tract, and three-vessel-and-trachea views~\cite{carvalho2023isuog,hernandezcruz2025scoping}. Therefore, this task should be formulated as a view-aware multi-task problem involving both anatomical segmentation and abnormality classification.

Multi-task learning is well-suited to this setting because segmentation and classification can share visual representations while addressing complementary clinical objectives~\cite{caruana1997multitask,vandenhende2021multi}. Recent reviews describe multi-task learning in terms of both shared and task-specific representations~\cite{yu2025multitask}. For parameter-efficient adaptation, \textcolor{black}{multi-task low-rank adaptation (MTLoRA) extends low-rank adaptation (LoRA) with task-agnostic and task-specific modules}~\cite{agiza2024mtlora}. DiTASK investigates an alternative adaptation strategy based on diffeomorphic transformations of the singular values of weights, addressing interference during multi-task fine-tuning~\cite{mantri2025ditask}. Existing methods, such as EchoCare, show that a shared encoder with task-specific heads can support both anatomical localization and image-level classification~\cite{zhang2025echocare}. However, EchoCare does not explicitly encode view-specific clinical priors. As a result, it may treat all segmentation classes and classification labels as equally valid across views, which can lead to negative transfer and anatomically implausible predictions in fetal congenital heart disease analysis~\cite{vandenhende2021multi,standley2020tasks}.

\textcolor{black}{Semi-supervised learning (SSL)} is also important because dense fetal cardiac annotations are expensive and require expert knowledge~\cite{hernandezcruz2025scoping,lyu2025prototype}. Consistency-based methods use pseudo-labels from weakly augmented images to supervise strongly augmented counterparts~\cite{sohn2020fixmatch,yang2023unimatch}, often with perturbations such as CutMix or stochastic feature perturbations~\cite{yun2019cutmix,sajjadi2016regularization}. However, standard semi-supervised learning does not consider whether a pseudo-label is valid for the acquired view. A pseudo-label that is plausible in one view may be anatomically impossible in another, causing unlabeled training to amplify errors rather than reduce annotation dependence.

\begin{figure*}[h]
    \centering
    \includegraphics[
        width=1\linewidth,
        trim=10bp 110bp 80bp 0,
        clip
    ]{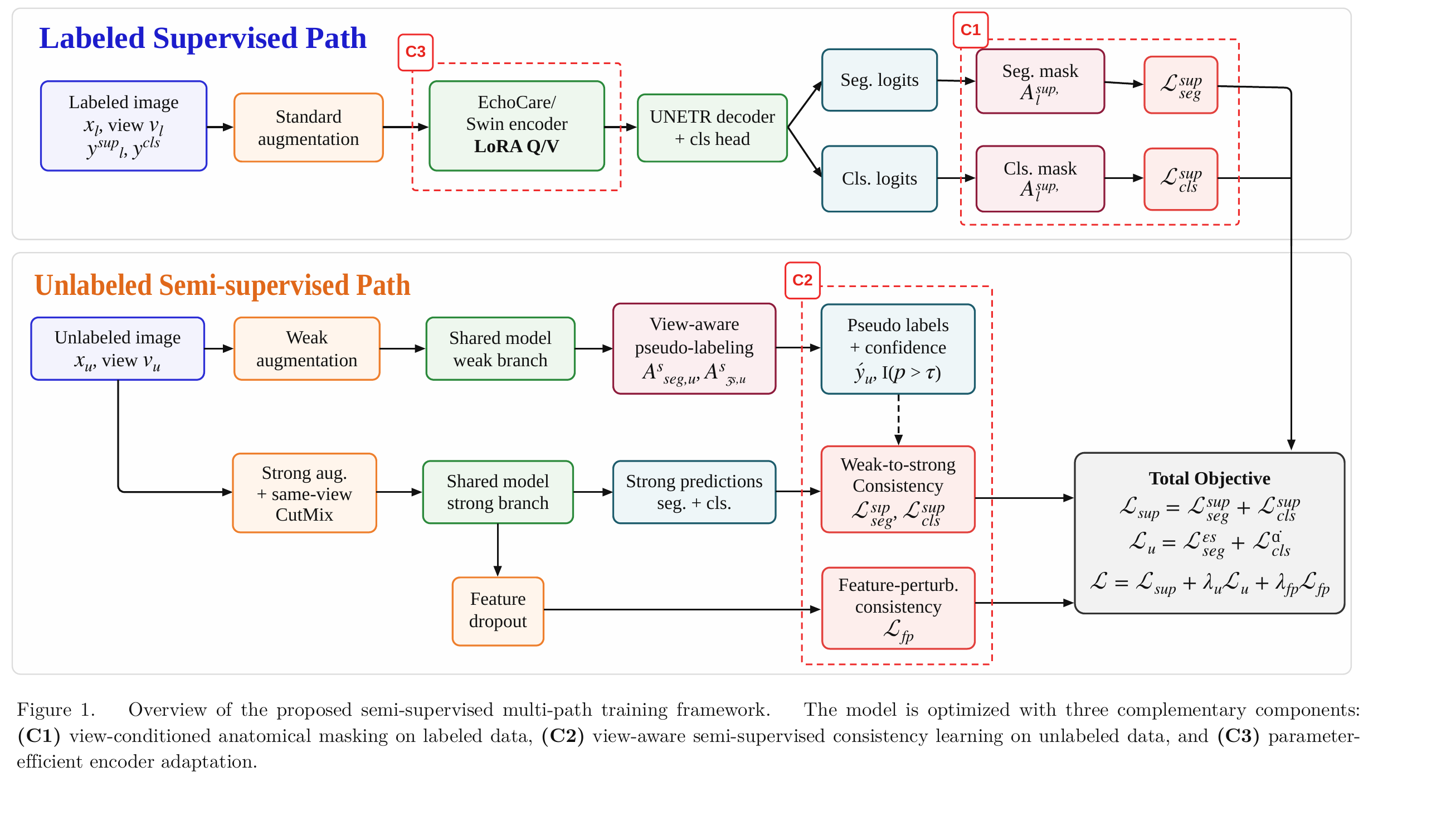}
    \caption{\textcolor{black}{Overview of \framework{} (View-Aware Semi-supervised Multi-Task), comprising (C1) view-conditioned anatomical masking, (C2) view-aware semi-supervised consistency learning with masked pseudo-labels, CutMix, and feature perturbation, and (C3) Low-Rank Adaptation (LoRA)-based parameter-efficient encoder adaptation with task-specific segmentation and classification heads. Given an ultrasound image ($x_i$) and its view index ($v_i$), \framework{} aligns masks, supervision, and pseudo-label generation with the predefined view-specific label sets. The shifted-window (Swin) encoder uses query and value (Q/V) projections. The U-Net Transformer (UNETR) decoder predicts segmentation masks (seg.), and the classification head predicts disease labels (cls.).}}
    \label{fig:placeholder}
\end{figure*}

To address view-incompatible supervision in fetal cardiac ultrasound, we present \textcolor{black}{the View-Aware Semi-supervised Multi-Task (\framework) framework} for anatomical segmentation and image-level classification. Our contributions are summarized as follows:
\begin{enumerate}
    \item We introduce view-conditioned anatomical masking to restrict segmentation and classification supervision to predefined view-compatible label sets, including supervision derived from unlabeled images.

    \item We integrate these anatomical constraints into semi-supervised consistency learning and use LoRA for parameter-efficient adaptation of an ultrasound-pretrained encoder with task-specific segmentation and classification heads.

    \item We evaluate the framework through original internal comparisons,
     a five-stage, three-seed progressive component ablation, and a separate
     LoRA comparison, together with qualitative external assessment on the \textcolor{black}{Congenital Anomaly Recognition with Diagnostic Images and Unified Medical Records (CARDIUM) dataset}.
\end{enumerate}

\section{Method}
We describe the View-Aware Semi-supervised Multi-Task (VAST) framework in three subsections: view-conditioned anatomical masking, view-aware semi-supervised consistency learning, and parameter-efficient encoder adaptation. As illustrated in Fig.~\ref{fig:placeholder}, the framework jointly optimizes supervised and semi-supervised objectives for fetal cardiac ultrasound segmentation and classification.

Each sample consists of an ultrasound image $x_i$ and its associated view index $v_i \in \{0,1,2,3\}$, corresponding to 4CH, LVOT, RVOT, and 3VT, respectively. \framework{} uses this view metadata to select the appropriate supervision and evaluation masks, aligning anatomical segmentation and classification with the predefined view-specific label sets. This formulation supports the joint analysis of the individual ultrasound images while explicitly incorporating acquisition-view information.

\subsection{C1: View-Aware Anatomical Masking}
C1 encodes the view-dependent validity of anatomical and diagnostic labels in fetal cardiac ultrasound. Let \(v_i\) denote the standard view of image \(x_i\), including the 4CH, LVOT, RVOT, and 3VT views. For each view \(v\), we define a valid segmentation label set \(A^{\mathrm{seg}}_v\) and a valid classification label set \(A^{\mathrm{cls}}_v\), specifying which anatomical structures and CHD labels can be supervised or pseudo-labeled in that view.

For segmentation, invalid anatomical classes are masked before prediction or pseudo-label generation. Given the segmentation logit \(z_{i,c,h,w}\) for class \(c\) at pixel \((h,w)\), the view-masked logit is
\[
\tilde{z}_{i,c,h,w} =
\begin{cases}
z_{i,c,h,w}, & c \in A^{\mathrm{seg}}_{v_i}, \\ 
-\infty, & c \notin A^{\mathrm{seg}}_{v_i}.
\end{cases}
\]
This ensures that the subsequent softmax or argmax operation selects only anatomical structures valid for the acquired view.

For classification, the same idea is applied at the loss level. Given the classification logit \(a_{i,k}\) and binary label \(y_{i,k}\), binary cross-entropy \textcolor{black}{(BCE)} is averaged only over view-compatible disease labels:
\[
\mathcal{L}_{\mathrm{cls}}
=
\frac{
\sum_{i,k} m_{i,k}\,\mathrm{BCE}(a_{i,k}, y_{i,k})
}{
\sum_{i,k} m_{i,k} + \epsilon
},
\;
m_{i,k} = \mathbb{I}\left[k \in A^{\mathrm{cls}}_{v_i}\right].
\]
The same masks are used during supervised learning and pseudo-label selection for unlabeled data. Therefore, C1 prevents both segmentation and classification supervision from using labels that are clinically invalid for the corresponding view.

\subsection{C2: View-Aware Semi-Supervised Consistency Learning}
C2 exploits unlabeled images through view-aware consistency learning. The key idea is to generate pseudo-labels from weakly augmented images, while accepting them only when they are both confident and valid under the view-specific masks defined in C1. For labeled images, segmentation is supervised by the average of cross-entropy \textcolor{black}{(CE)} and Dice loss~\cite{milletari2016vnet}:
\[
\begin{gathered}
\mathcal{L}^{\mathrm{seg}}_{\mathrm{sup}}
=
\frac{1}{2}
\left[
\mathrm{CE}(\tilde{z}_x, y_x^{\mathrm{seg}})
+
\mathrm{Dice}(p_x, y_x^{\mathrm{seg}})
\right],
\\
\qquad
p_x=\mathrm{softmax}(\tilde{z}_x).
\end{gathered}
\]
Classification is supervised using the masked binary cross-entropy defined in C1.

For an unlabeled image \(u\), the weakly augmented prediction is first masked by C1 and then converted into segmentation pseudo-labels:
\[
\hat{y}^{\mathrm{seg}}_u=\arg\max_c \tilde{z}^{w}_{u,c},
\qquad
q_u=\max_c \mathrm{softmax}(\tilde{z}^{w}_u)_c .
\]
The strongly augmented prediction is supervised only at pixels satisfying \(q_u \ge \tau_{\mathrm{seg}}\), where \(\tau_{\mathrm{seg}}=0.9\).

For classification, the weak branch outputs a probability \(p^w_{u,k}\) for each disease label \(k\). A label is used for consistency training only when it is valid for the acquired view, and the weak probability is confident, i.e.,
\[
m^u_{u,k}
=
\mathbb{I}\left[k \in A^{\mathrm{cls}}_{v_u}\right]
\cdot
\mathbb{I}\left[
p^w_{u,k}\ge \tau_+
\ \vee\
p^w_{u,k}\le 1-\tau_-
\right],
\]
with \(\tau_+=\tau_-=0.8\). The strong prediction is matched to these accepted weak probabilities using masked binary cross-entropy.

We further apply CutMix and feature perturbation consistency to strengthen the unlabeled branch. For CutMix samples, the segmentation pseudo-labels and confidence masks are mixed using the same spatial region as the input image, keeping supervision aligned with the mixed image. Feature perturbation consistency matches perturbed predictions to the weak predictions under the same view-valid masks. The overall objective is
\[
\begin{aligned}
\mathcal{L}
&=
\mathcal{L}^{\mathrm{seg}}_{\mathrm{sup}}
+
\mathcal{L}^{\mathrm{cls}}_{\mathrm{sup}}
\\
&+
\lambda_{\mathrm{seg}}\mathcal{L}^{\mathrm{seg}}_{\mathrm{u}}
+
\lambda_{\mathrm{cls}}\mathcal{L}^{\mathrm{cls}}_{\mathrm{u}}
\\
&+
\lambda_{\mathrm{mix}}\mathcal{L}_{\mathrm{mix}}
+
\lambda_{\mathrm{fp}}\mathcal{L}_{\mathrm{fp}},
\end{aligned}
\]
where all unlabeled terms are computed only from confident and view-compatible pseudo-labels.

\subsection{C3: Parameter-Efficient Encoder Adaptation}
C3 adapts an ultrasound-pretrained EchoCare-style \textcolor{black}{shifted-window (Swin) U-Net Transformer (UNETR)} segmentation backbone for multi-task fetal cardiac ultrasound analysis~\cite{zhang2025echocare,liu2021swin,hatamizadeh2022swinunetr}. Grayscale ultrasound images are first mapped to three channels using a \(1\times1\) input adapter. The shared encoder follows a Swin Transformer configuration with a window size of \(8\times8\) and an embedding dimension of 128. The segmentation decoder follows UNETR-style skip connections and outputs \(C\) anatomical logits.

To adapt the pretrained encoder efficiently, the original Swin encoder weights are frozen, and LoRA updates are inserted into the query and value projections of each window-attention block~\cite{hu2022lora,huang2026grounding}:
\[
\Delta q = \frac{\alpha}{r} B_q A_q x,
\qquad
\Delta v = \frac{\alpha}{r} B_v A_v x.
\]
In our implementation, the rank is set to \(r=5\) and the scaling factor to \(\alpha=5\). Only the LoRA parameters, the input adapter, the decoder blocks, and the task-specific heads are trained.

The classification head shares the adapted encoder with the segmentation decoder. It applies global average pooling and max pooling to the bottleneck features, concatenates the two descriptors, and predicts multi-label disease probabilities using a lightweight multilayer perceptron with dropout. This design preserves the ultrasound-pretrained representation while allowing efficient adaptation for both anatomical segmentation and disease classification.

\section{Experiments}
We used the \textcolor{black}{Fetus 2026 Challenge dataset~\cite{fetus2026challenge}} for training and validation, and the CARDIUM dataset~\cite{vega2025cardium} for qualitative external evaluation.

The Fetus 2026 Challenge dataset is a multi-center, multi-device dataset for fetal echocardiography segmentation and classification, comprising 2,800 training images, with annotations covering 14 anatomical structures and 7 CHD categories. \textcolor{black}{These include ventricular septal defect (VSD), double-outlet right ventricle (DORV), and right aortic arch (RAA). We retain the dataset codes AVSA, AH, AVS, and PVS for the other four categories.} Images were acquired across clinical centers using multiple ultrasound systems, including the GE Voluson E10, Philips Affiniti 70, and others, capturing real-world imaging variability (e.g., motion artifacts, speckle noise) on patients (> 18 years old) in their second and early third trimester of gestation. Images consist of four fetal ultrasound standard views (4CH, LVOT, RVOT, and 3VT).

\textcolor{black}{Of the 2,800 brightness-mode (B-mode) images, 391 had pixel-wise masks and image-level diagnostic labels. We used 311 labeled and all 2,409 unlabeled images for training. The remaining 80 labeled images formed the validation split, with 20 per view (Table~\ref{tab:dataset_split}).} The internal validation subset was sampled at the image level within each acquisition view. An audit found no shared image indices or pixel-identical images between the training and internal validation subsets. Patient identifiers were unavailable in the local files and split metadata, so patient-level independence could not be verified. The absence of exact duplicates does not preclude the possibility that different images of the same fetus appear in both subsets.

\begin{table}[h]
\centering
\caption{\textcolor{black}{Fetus Dataset Split (4CH, four-chamber; LVOT, left ventricular outflow tract; RVOT, right ventricular outflow tract; 3VT, three-vessel-and-trachea)}}
\label{tab:dataset_split}
\fontsize{8}{9.5}\selectfont
\begin{tabular}{cccccc}
\toprule
\textbf{Split} & \textbf{4CH} & \textbf{LVOT} & \textbf{RVOT} & \textbf{3VT} & \textbf{Total} \\
\midrule
Labeled training   & 94  & 75  & 70  & 72  & 311 \\
Unlabeled training & 962 & 497 & 453 & 497 & 2409 \\
Validation         & 20  & 20  & 20  & 20  & 80 \\
\bottomrule
\end{tabular}
\end{table}

The CARDIUM dataset provides fetal cardiac ultrasound images and patient-level clinical labels~\cite{vega2025cardium}. For the CARDIUM images used in this study, compatible pixel-level anatomical reference masks were unavailable. Clinical diagnostic labels cannot serve as reference masks for computing Dice or normalized surface Dice. CARDIUM was therefore used for qualitative inspection of model outputs, without reporting external segmentation accuracy.

We also assessed the public Second Trimester Fetal Echocardiography Data Set for Image Segmentation~\cite{Stoean2022}. Its anatomical annotations could serve as a potential external segmentation resource. However, a common-structure mapping between its contour definitions and the model's numerical anatomical labels could not be verified from the materials examined. Frame-level acquisition views were also not verified, preventing direct reuse of the current view-conditioned evaluation protocol. Consequently, no quantitative external results are reported from this dataset. A partial-class evaluation would require verified common anatomical targets and a prespecified view-handling protocol.

We report three groups of experiments. The original single-run comparisons
are retained as exploratory analyses. We additionally conduct a five-stage,
three-seed progressive ablation to quantify the observed changes as
components are introduced. A separate three-seed LoRA comparison evaluates
adaptation in the setting with the same-view CutMix.

\textbf{Progressive Ablation Protocol.}
\textcolor{black}{Starting from a supervised baseline (Stage 0), we added weak-to-strong consistency learning (Stage 1), training-time view masking (Stage 2), LoRA (Stage 3), and finally same-view CutMix and feature perturbation (Stage 4).} All stages share the pretrained encoder architecture, input adapter, decoder, and classification head. The original encoder weights remain frozen throughout. The zero-initialized LoRA residuals are frozen in Stages 0--2 and trainable in Stages 3--4.

Each configuration is trained with seeds 42, 123, and 2026 for 120 epochs, using $256\times256$ inputs, batch size 8, \textcolor{black}{automatic mixed precision in the Brain Floating Point 16 (bfloat16) format}, and gradient clipping at 1.0. The labeled training and validation splits are identical across stages, and the SSL stages use the same unlabeled training pool. Labeled samples are repeated to maintain 301 optimizer updates per epoch, including in the supervised baseline. Checkpoint selection follows the same composite validation-score rule used below. Evaluation-time segmentation view constraints and classification view-eligible slots are fixed across all stages, with a classification threshold of 0.5. Thus, the view-masking comparison concerns its use during training. Results are reported as the mean and sample standard deviation across seeds. Adjacent-stage increments are computed from differences matched by seed. The reported outcomes are from the validation split used for checkpoint selection.

To directly evaluate LoRA adaptation, we additionally conducted a controlled three-seed comparison between \framework{} without LoRA adaptation and \framework{} with LoRA. Both configurations retained semi-supervised learning, view-conditioned anatomical masking, and same-view CutMix. The pretrained encoder weights remained frozen in both configurations. In the no-LoRA setting, the zero-initialized LoRA residual branches were frozen, while the input adapter, decoder, and task-specific heads remained trainable.

Both configurations used the same data split, augmentations, losses, pseudo-label thresholds, optimizer, learning-rate schedule, and checkpoint-selection rule. Each configuration was trained for 120 epochs with a batch size of 8 and 1 data-loading worker, using seeds 42, 123, and 2026. We report the mean and sample standard deviation across the three runs.\footnote{The no-LoRA run with seed 2026 was resumed after a scheduler wall-time interruption. Model and optimizer states were restored, but the checkpoint did not contain random-number-generator states; therefore, the resumed run is not an exact continuation of the uninterrupted random trajectory.}

All images were resized to \(256\times256\) during training. Validation predictions were upsampled to the original resolution before computing segmentation metrics. Labeled images used random flips, affine transformations, elastic deformation, and contrast augmentation~\cite{ronneberger2015unet}. Unlabeled images were subjected to stronger perturbations for consistency learning, including affine transformations, elastic deformation, contrast adjustment, Gaussian noise, and coarse dropout~\cite{sohn2020fixmatch,yang2023unimatch}. We trained all models with batch size 8 using AdamW, with a backbone learning rate of \(10^{-4}\), a head learning rate of \(10^{-3}\), polynomial learning-rate decay with exponent 0.9, and automatic mixed precision. \textcolor{black}{We report the Dice similarity coefficient (DSC) and normalized surface Dice (NSD) with a two-pixel surface tolerance. The macro-averaged F1 score (Macro-F1) is the unweighted mean of the seven class-specific F1 scores, each calculated on the views eligible for that class.} A fixed threshold of $0.5$ is used for the primary threshold-dependent analysis.

The original checkpoint-selection rule was
\[
\mathrm{Score}
=
\frac{\mathrm{MeanDice}+\mathrm{MeanNSD}}{2}
+
100\cdot\mathrm{MacroF1}_{0.5},
\]
with Dice and NSD expressed as percentages. This rule was used only for checkpoint selection; segmentation and classification outcomes are reported separately. The post hoc per-class threshold search is treated as an exploratory analysis.

Classification is evaluated as an exploratory image-level multi-label task; the present evaluation does not establish performance for patient-level screening or definitive CHD subtype diagnosis. 

\begin{figure*}[!t]
    \centering
    \includegraphics[width=1\linewidth]{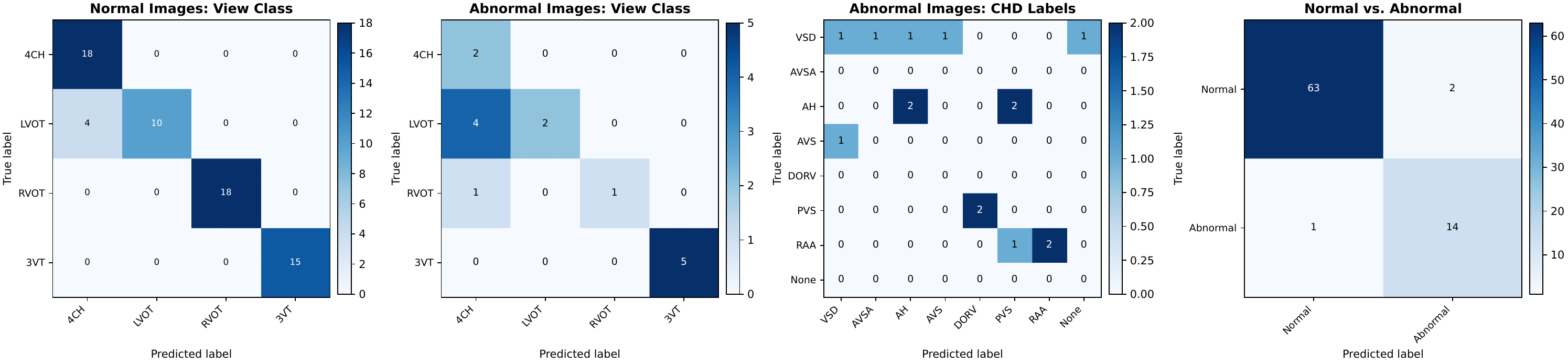}
    \caption{\textcolor{black}{Confusion matrices for the internal validation split. The first two panels show the four-chamber (4CH), left ventricular outflow tract (LVOT), right ventricular outflow tract (RVOT), and three-vessel-and-trachea (3VT) views. The third panel shows congenital heart disease (CHD) labels as defined in Table~\ref{tab:class_auc}. The last panel shows binary classification, with 63 of 65 normal and 14 of 15 abnormal images classified correctly.}}
    \label{fig:four_confusion_matrices_grid}
\end{figure*}

\textbf{Exploratory Internal Comparisons.}
Table~\ref{tab:main_results} presents the original single-run comparisons. All classification results use a fixed threshold of 0.5. These single-run configurations are distinct from the controlled three-seed LoRA ablation report in Table~\ref{tab:lora_ablation}. \framework{} with random CutMix achieved Dice, NSD, and Macro-F1 values of $77.92\%$, $54.89\%$, and $0.4051$, compared with $70.74\%$, $50.56\%$, and $0.3531$ for supervised EchoCare. These correspond to absolute differences of 7.18 percentage points, 4.33 percentage points, and 0.0520, respectively. Among the two \framework{} configurations, same-view CutMix yielded higher segmentation scores, whereas random CutMix yielded higher Macro-F1. These results describe the observed performance of the configurations; they do not independently establish the contribution of each component.

\begin{table}[h]
\centering
\caption{\textcolor{black}{Exploratory Single-Run Comparisons (SSL = semi-supervised learning; NSD = normalized surface Dice; Macro-F1 = macro-averaged F1 score)}}
\label{tab:main_results}
\fontsize{8}{9.5}\selectfont
\setlength{\tabcolsep}{1pt}
\begin{tabular*}{\columnwidth}{@{\extracolsep{\fill}}cccc@{}}
\toprule
\textbf{Experiment setting} & \textbf{Dice (\%)} & \textbf{NSD (\%)} & \textbf{Macro-F1@0.5} \\
\midrule
EchoCare supervised
& $70.74$ & $50.56$ & $0.3531$ \\

EchoCare SSL \textcolor{black}{(no view mask)}
& $59.68$ & $39.31$ & $0.3051$ \\

EchoCare SSL \textcolor{black}{(no class loss)}
& $\mathbf{79.29}$ & $\mathbf{55.91}$ & $0.1352$ \\

\framework{} (same-view CutMix)
& $78.65$ & $55.32$ & $0.3611$ \\

\framework{} (random CutMix)
& $77.92$ & $54.89$ & $\mathbf{0.4051}$ \\
\bottomrule
\end{tabular*}
\end{table}


\section{Results} 

\subsection{Progressive Component Ablation}
\textcolor{black}{Table~\ref{tab:progressive_ablation} reports the five cumulative stages. A 1 indicates that a component was enabled and a 0 that it was disabled. Table~\ref{tab:progressive_increments} shows changes between consecutive stages, matched by seed. We report means and sample standard deviations across seeds 42, 123, and 2026. The final stage adds same-view CutMix and feature perturbation together, so their individual effects cannot be separated. Dice and NSD changes are in percentage points. Macro-F1 changes use the 0--1 scale at a threshold of 0.5. All three metrics come from the same selected checkpoint for each run.}

\begin{table}[h]
\centering
\caption{\textcolor{black}{Progressive Component Ablation (SSL = semi-supervised learning; VM = view masking; LoRA = low-rank adaptation; CM = CutMix; FP = feature perturbation)}} 
\label{tab:progressive_ablation}
\fontsize{8}{9.5}\selectfont
\setlength{\tabcolsep}{3pt}
\resizebox{\linewidth}{!}{%
\begin{tabular}{@{}ccccccrrr@{}}
\toprule
\textbf{Stage} & \textbf{SSL} & \textbf{VM} & \textbf{LoRA} & \textbf{CM} & \textbf{FP}
& \textbf{Dice (\%)} & \textbf{NSD (\%)} & \textbf{Macro-F1@0.5} \\
\midrule
0 & 0 & 0 & 0 & 0 & 0
& $70.8775\pm0.3589$ & $49.4868\pm0.4918$ & $0.1993\pm0.0370$ \\
1 & 1 & 0 & 0 & 0 & 0
& $70.8708\pm2.8711$ & $47.9548\pm3.5187$ & $0.1560\pm0.0298$ \\
2 & 1 & 1 & 0 & 0 & 0
& $\mathbf{80.4077}\pm0.2980$ & $\mathbf{58.4939}\pm0.1614$ & $0.1235\pm0.0023$ \\
3 & 1 & 1 & 1 & 0 & 0
& $80.0436\pm0.2947$ & $58.3962\pm0.4047$ & $0.1222\pm0.0000$ \\
4 & 1 & 1 & 1 & 1 & 1
& $79.5909\pm0.9260$ & $57.1621\pm1.4227$ & $\mathbf{0.3598}\pm0.0464$ \\
\bottomrule
\end{tabular}%
}
\end{table}

\begin{table}[h]
\centering
\caption{\textcolor{black}{Adjacent-Stage Increments in the Progressive Ablation (pp = percentage points)}}
\label{tab:progressive_increments}
\fontsize{8}{9.5}\selectfont
\setlength{\tabcolsep}{3pt}
\resizebox{\linewidth}{!}{%
\begin{tabular}{@{}clrrr@{}}
\toprule
\textbf{Transition} & \textbf{Added components}
& \textbf{$\Delta$Dice (pp)} & \textbf{$\Delta$NSD (pp)} & \textbf{$\Delta$Macro-F1}\\
\midrule
$0\rightarrow1$ & SSL
& $-0.0066\pm2.5148$ & $-1.5320\pm3.1895$ & $-0.0433\pm0.0543$ \\
$1\rightarrow2$ & VM
& $+9.5368\pm2.9838$ & $+10.5391\pm3.6362$ & $-0.0325\pm0.0292$ \\
$2\rightarrow3$ & LoRA
& $-0.3640\pm0.0608$ & $-0.0978\pm0.5065$ & $-0.0013\pm0.0023$ \\
$3\rightarrow4$ & CM + FP
& $-0.4527\pm1.0603$ & $-1.2341\pm1.3068$ & $+0.2376\pm0.0464$ \\
\bottomrule
\end{tabular}%
}
\end{table}

\subsection{Separate LoRA Ablation with Same-View CutMix}
As shown in Table~\ref{tab:lora_ablation}, both configurations retain SSL, view-conditioned anatomical masking, and same-view CutMix. In this setting, LoRA increased mean Macro-F1 from $0.2912\pm0.0414$ to $0.3425\pm0.0472$, an absolute difference of 0.0513, while segmentation metrics remained close. This comparison differs from Stages 2--3 in Table~\ref{tab:progressive_ablation}, where CutMix and feature perturbation are absent. The observed LoRA differences, therefore, apply to their respective training configurations.

\begin{table}[h]
\centering
\caption{\textcolor{black}{Controlled LoRA Ablation with Same-View CutMix (NSD = normalized surface Dice; Macro-F1 = macro-averaged F1 score)}}
\label{tab:lora_ablation}
\fontsize{8}{9.5}\selectfont
\setlength{\tabcolsep}{1pt}
\begin{tabular*}{\columnwidth}{@{\extracolsep{\fill}}cccc@{}}
\toprule
\textbf{Configuration} & \textbf{Dice (\%)} & \textbf{NSD (\%)} & \textbf{Macro-F1@0.5} \\
\midrule
\framework{} \textcolor{black}{without} LoRA
& $80.20 \pm 0.36$
& $57.96 \pm 0.69$
& $0.2912 \pm 0.0414$ \\
\framework{} with LoRA
& $79.97 \pm 0.65$
& $58.02 \pm 0.59$
& $0.3425 \pm 0.0472$ \\
\bottomrule
\end{tabular*}
\end{table}

\subsection{Disease Classification Performance}
Fig.~\ref{fig:four_confusion_matrices_grid} summarizes disease classification behavior on the validation split. The normal-versus-abnormal matrix records correct predictions for 63 of 65 normal images and 14 of 15 abnormal images on the internal validation split. These binary results summarize a different endpoint from fine-grained CHD classification, for which several categories remain confused or missed. The model detects several disease categories, including AH, PVS, and RAA, but predictions are sparse, and some classes are confused or missed. For example, VSD cases are distributed across multiple predicted labels, suggesting ambiguity in subtype-level classification. 

\subsection{Additional Per-Class Evaluation}
To complement the original classification analysis, we evaluated the Full VAST model with the same-view CutMix from the controlled LoRA experiment, using seed 42 and the checkpoint selected by the original validation-score criterion. This checkpoint achieved a Macro-F1 of 0.3010 and is distinct from the original random-CutMix model reported in Table~\ref{tab:main_results}. Seed 42 was fixed for detailed reporting before inspecting these additional per-class results.

Each disease category was evaluated within its predefined view-specific evaluation set using a fixed decision threshold of 0.5. We computed \textcolor{black}{95\% confidence intervals} from 2,000 image-level bootstrap resamples within each class-specific evaluation set. Undefined bootstrap estimates were excluded, and an interval was reported only when at least 80\% of the resamples yielded a defined estimate. These intervals characterize internal validation uncertainty conditional on the selected checkpoint; they do not account for checkpoint selection or within-patient dependence.

Table~\ref{tab:class_auc} reports class distributions and the area under the receiver operating characteristic curve (AUROC). Table~\ref{tab:class_threshold_metrics} reports precision, recall/sensitivity, specificity, and F1. A dash denotes an undefined estimate, whereas NA denotes an unavailable confidence interval.

\begin{table}[h]
\centering
\caption{\textcolor{black}{Per-Class Area Under the Receiver Operating Characteristic Curve (AUROC). $N$ = sample size; CI = confidence interval. A dash denotes an undefined estimate. Disease labels follow the FETUS nomenclature.}}
\label{tab:class_auc}
\fontsize{8}{9.5}\selectfont
\setlength{\tabcolsep}{3pt}
\begin{tabular}{ccccc}
\toprule
\textbf{Class} & \textbf{$N$} & \textbf{Positive} & \textbf{Negative} & \textbf{AUROC [95\% CI]} \\
\midrule
VSD  & 40 & 5 & 35 & 0.783 [0.502, 0.973] \\
AVSA & 20 & 0 & 20 & --- \\
AH   & 40 & 4 & 36 & 0.868 [0.667, 1.000] \\
AVS  & 20 & 1 & 19 & 0.158 [NA] \\
DORV & 20 & 0 & 20 & --- \\
PVS  & 40 & 2 & 38 & 0.816 [0.579, 1.000] \\
RAA  & 20 & 3 & 17 & 1.000 [1.000, 1.000] \\
\bottomrule
\end{tabular}
\end{table}

\begin{table*}[h]
\centering
\caption{\textcolor{black}{Per-Class Classification Performance with Same-View CutMix (Seed 42; threshold 0.5). Brackets Give 95\% Bootstrap Confidence Intervals.}}
\label{tab:class_threshold_metrics}
\fontsize{8}{9.5}\selectfont
\setlength{\tabcolsep}{3pt}
\begin{tabular}{ccccc}
\toprule
\textbf{Class} & \textbf{Precision} & \textbf{Recall} / \textbf{Sensitivity} & \textbf{Specificity} & \textbf{F1} \\
\midrule
VSD
& 0.333 [0.000, 1.000]
& 0.200 [0.000, 0.667]
& 0.943 [0.853, 1.000]
& 0.250 [0.000, 0.667] \\

AVSA
& 0.000 [0.000, 0.000]
& ---
& 0.850 [0.700, 1.000]
& 0.000 [0.000, 0.000] \\

AH
& 0.500 [0.000, 1.000]
& 0.750 [0.000, 1.000]
& 0.917 [0.816, 1.000]
& 0.600 [0.000, 0.909] \\

AVS
& 0.000 [0.000, 0.000]
& 0.000 [NA]
& 0.842 [0.667, 1.000]
& 0.000 [0.000, 0.000] \\

DORV
& 0.000 [0.000, 0.000]
& ---
& 0.900 [0.750, 1.000]
& 0.000 [0.000, 0.000] \\

PVS
& 0.333 [0.000, 1.000]
& 0.500 [0.000, 1.000]
& 0.947 [0.868, 1.000]
& 0.400 [0.000, 1.000] \\

RAA
& 0.750 [0.000, 1.000]
& 1.000 [1.000, 1.000]
& 0.941 [0.812, 1.000]
& 0.857 [0.000, 1.000] \\
\bottomrule
\end{tabular}
\end{table*}

The results show variation across disease categories. AH and RAA achieved F1 scores of 0.600 and 0.857, respectively, whereas VSD and PVS achieved 0.250 and 0.400. AVSA and DORV had no positive validation examples, making their AUROC and sensitivity undefined. Their zero precision and F1 estimates reflect false-positive predictions in negative-only evaluation sets, rather than evidence of sensitivity to these conditions.

AVS had a positive example. Its AUROC was 0.158, but only 1,255 of 2,000 resamples produced a defined AUROC and sensitivity, below the interval-reporting threshold. The degenerate RAA AUROC interval reflects perfect ranking among the three positive and 17 negative examples in this sample; it does not establish perfect population performance.

\subsection{Correctly Classified Internal Example}
\begin{figure}[h]
    \centering
    \includegraphics[width=1\linewidth, trim={0 0 0 0},clip]
    {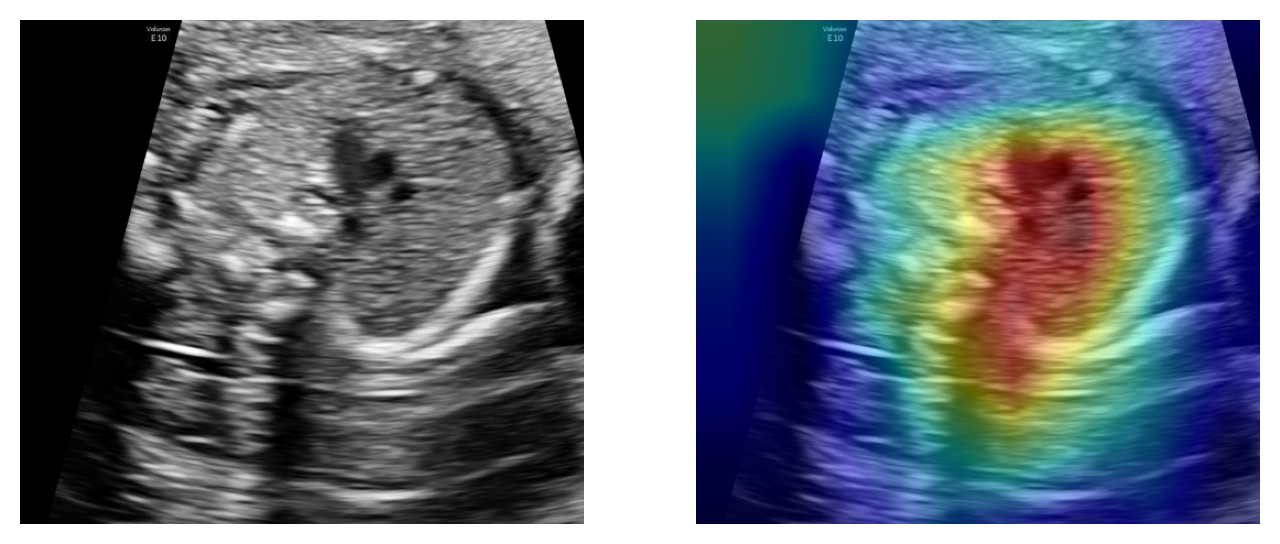}
    \caption{\textcolor{black}{Gradient-weighted Class Activation Mapping (Grad-CAM) for a correctly classified internal validation image (ID 198). Left: the original three-vessel-and-trachea (3VT) view. Right: Grad-CAM for the right aortic arch (RAA) class using the full View-Aware Semi-supervised Multi-Task (VAST) model with same-view CutMix (seed 42). The reference label is RAA-positive, and the predicted probability is 0.999987 at threshold 0.5. The heatmap visualizes contributions to the class score; it does not independently establish the localization of pathology.}}
    \label{fig:gradcam_success}
\end{figure}

Fig.~\ref{fig:gradcam_success} presents a correctly classified RAA-positive internal validation image using Full VAST with the same-view CutMix (seed 42). At the fixed threshold of 0.5, all disease labels eligible for this view were correctly classified. The example was selected in image-ID order from correctly classified positive cases, rather than according to the heatmap's appearance.

\subsection{Qualitative External Assessment}
\begin{figure}[h]
    \centering
    \includegraphics[
        width=1\linewidth,
        trim=0 0 0 16bp,
        clip
    ]{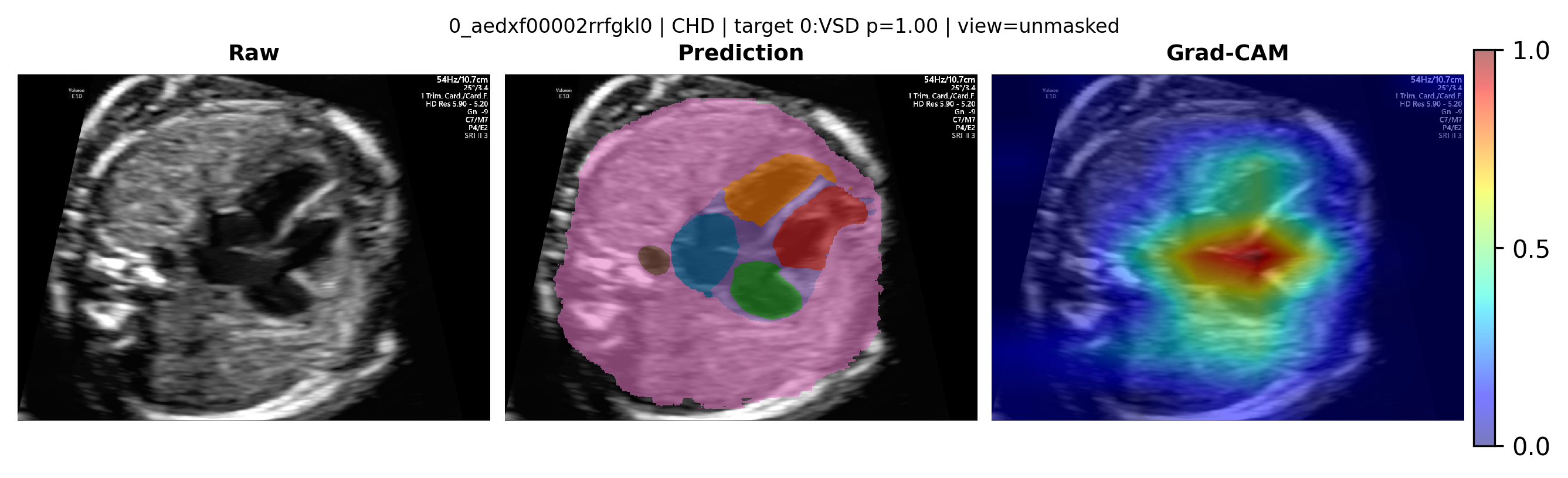}
    \caption{\textcolor{black}{Raw image, predicted segmentation masks, and Gradient-weighted Class Activation Mapping (Grad-CAM) for one example from the Congenital Anomaly Recognition with Diagnostic Images and Unified Medical Records (CARDIUM) dataset. Left: the raw fetal cardiac ultrasound image. Center: the predicted segmentation masks. Right: the Grad-CAM visualization for the predicted class. The heatmap visualizes contributions to the class score; it does not independently establish the localization of pathology.}}
    \label{fig:cardium_05_0_aedxf00002rrfgkl0_inference}
\end{figure}

Fig.~\ref{fig:cardium_05_0_aedxf00002rrfgkl0_inference} illustrates the model's outputs on an image from the CARDIUM dataset. The predicted masks and activation map provide a qualitative view of the model's behavior: both correctly highlight the regions corresponding to the ventricles and atria in the four-chamber (4CH) view.

\section{Conclusion and Limitations}
We presented \framework{}, a View-Aware Semi-supervised Multi-Task framework that incorporates acquisition-view information into anatomical supervision, pseudo-label consistency learning, and parameter-efficient encoder adaptation. The progressive ablation showed the largest segmentation increment when training-time view masking was introduced, while the complete \framework{} achieved the highest mean classification Macro-F1. LoRA did not improve the three metric means in the progressive sequence, although a separate comparison with the same-view CutMix showed a higher mean Macro-F1 with LoRA. These observations indicate configuration-dependent performance differences across the segmentation and classification tasks. Fine-grained classification remains challenging. 

\textcolor{black}{\textbf{External Validation and Generalizability.}}
Quantitative external segmentation performance remains unestablished. The CARDIUM examples provide qualitative observations, and a verified common-structure evaluation protocol was not established for the alternative public segmentation dataset examined. Consequently, the internal Dice and NSD results should not be interpreted as estimates of accuracy at an independent institution or across different scanners, acquisition protocols, gestational ages, or disease distributions. Domain shifts in image appearance and annotation conventions may alter performance, but the magnitude and direction of these changes have not been measured.

The internal image-level split does not provide a held-out-center or held-out-scanner evaluation, and patient-level independence could not be verified. Multiple centers or devices in the source dataset do not by themselves establish generalization to unseen clinical settings. Repeated training seeds characterize variation within the same internal evaluation setting and do not replace external validation. The present findings therefore support performance under the studied internal protocol, while external segmentation accuracy and clinical transferability remain unresolved.

Further evaluation should use independent patient-level external test sets with verified common anatomical reference masks and a prespecified protocol for acquisition-view information. Model selection should be performed on the internal data, and any target-domain adaptation should be evaluated on an untouched external test set. For video-based data, uncertainty should account for patient or scan-level clustering
instead of treating adjacent frames as independent samples. These evaluations are needed before making claims about robustness across clinical sites or deployment settings.

\section*{Data Available}
\textcolor{black}{For access to Fetus 2026 and CARDIUM, contact the dataset providers~\cite{fetus2026challenge,vega2025cardium}. The repository provides code only, without images or split lists.} The code is available at \url{https://github.com/Kelvin6657/VAST}.

\section*{Conflict of Interest}
The authors declare no conflict of interest.

\section*{Author Contributions}
\textcolor{black}{Qiujin Wang: Conceptualization, methodology, software, formal analysis, investigation, visualization, and writing---original draft. Wenzheng Huang: Software, experiments, validation, and writing---review and editing. Jiachen Yuan: Data curation, investigation, validation, and writing---review and editing. Zhennong Chen: Methodology, supervision, and writing---review and editing. Silvia Spinato: Clinical expertise, clinical interpretation, and writing---review and editing. Netzahualcoyotl Hernandez-Cruz: Conceptualization, methodology, supervision, project administration, and writing---review and editing.}
\section*{Funding}
\textcolor{black}{This work was supported by the Research Development Fund (Grant No.~RDF-25-01-076).}

\bibliographystyle{IEEEtran}
\bibliography{references}

@inproceedings{ronneberger2015unet,
  title={U-Net: Convolutional Networks for Biomedical Image Segmentation},
  author={Ronneberger, Olaf and Fischer, Philipp and Brox, Thomas},
  booktitle={Medical Image Computing and Computer-Assisted Intervention},
  pages={234--241},
  year={2015},
  organization={Springer}
}

@article{lyu2025prototype,
  author={Lyu, Chongwen and Han, Kai and Liu, Lu and Chen, Jun and Ma, Lele and Pang, Zheng and Liu, Zhe},
  journal={IEEE Journal of Biomedical and Health Informatics}, 
  title={Bidirectional Prototype-Guided Consistency Constraint for Semi-Supervised Fetal Ultrasound Image Segmentation}, 
  year={2025},
  pages={1--13},
  doi={10.1109/JBHI.2025.3584236}
}

@inproceedings{vega2025cardium,
  title={{CARDIUM}: Congenital Anomaly Recognition with Diagnostic Images and Unified Medical Records},
  author={Vega, Daniela and Ceballos, Hannah V. and Vera, Javier S. and Rodriguez, Santiago and Perez, Alejandra and Castillo, Angela and Escobar, Maria and Londo{\~n}o, Dario and Sarmiento, Luis A. and Castro, Camila I. and Rodriguez, Nadiezhda and Brice{\~n}o, Juan C. and Arbelaez, Pablo},
  booktitle={Proceedings of the IEEE/CVF International Conference on Computer Vision Workshops},
  pages={1204--1213},
  month={October},
  year={2025}
}

@article{hernandezcruz2025scoping,
title = {A comprehensive scoping review on machine learning-based fetal echocardiography analysis},
journal = {Computers in Biology and Medicine},
volume = {186},
pages = {109666},
year = {2025},
issn = {0010-4825},
author = {Netzahualcoyotl Hernandez-Cruz and Olga Patey and Clare Teng and Aris T. Papageorghiou and J. Alison Noble},
doi = {10.1016/j.compbiomed.2025.109666}
}

@inproceedings{yang2023unimatch,
  title={Revisiting Weak-to-Strong Consistency in Semi-Supervised Semantic Segmentation},
  author={Yang, Lihe and Qi, Lei and Feng, Litong and Zhang, Wayne and Shi, Yinghuan},
  booktitle={Proceedings of the IEEE/CVF Conference on Computer Vision and Pattern Recognition},
  pages={7236--7246},
  year={2023}
}

@inproceedings{liu2021swin,
  title={Swin Transformer: Hierarchical Vision Transformer using Shifted Windows},
  author={Liu, Ze and Lin, Yutong and Cao, Yue and Hu, Han and Wei, Yixuan and Zhang, Zheng and Lin, Stephen and Guo, Baining},
  booktitle={Proceedings of the IEEE/CVF International Conference on Computer Vision},
  pages={10012--10022},
  year={2021}
}

@inproceedings{hatamizadeh2022swinunetr,
  title={Swin UNETR: Swin Transformers for Semantic Segmentation of Brain Tumors in MRI Images},
  author={Hatamizadeh, Ali and Nath, Vishwesh and Tang, Yucheng and Yang, Dong and Roth, Holger R. and Xu, Daguang},
  booktitle={Brainlesion: Glioma, Multiple Sclerosis, Stroke and Traumatic Brain Injuries},
  pages={272--284},
  year={2022},
  organization={Springer}
}

@inproceedings{hu2022lora,
  title={LoRA: Low-Rank Adaptation of Large Language Models},
  author={Hu, Edward J. and Shen, Yelong and Wallis, Phillip and Allen-Zhu, Zeyuan and Li, Yuanzhi and Wang, Shean and Wang, Lu and Chen, Weizhu},
  booktitle={International Conference on Learning Representations},
  year={2022}
}

@inproceedings{milletari2016vnet,
  title={V-Net: Fully Convolutional Neural Networks for Volumetric Medical Image Segmentation},
  author={Milletari, Fausto and Navab, Nassir and Ahmadi, Seyed-Ahmad},
  booktitle={2016 Fourth International Conference on 3D Vision},
  pages={565--571},
  year={2016},
  organization={IEEE}
}

@article{zhang2025echocare,
  title={{EchoCare}: A Fully Open and Generalizable Foundation Model for Ultrasound Clinical Applications},
  author={Zhang, Hantao and Wu, Yujia and Zhao, Minhui and Lin, Jianghao and Dou, Qi},
  journal={arXiv preprint arXiv:2509.11752},
  year={2025},
  eprint={2509.11752},
  archivePrefix={arXiv},
}

@inproceedings{yun2019cutmix,
  title={CutMix: Regularization Strategy to Train Strong Classifiers with Localizable Features},
  author={Yun, Sangdoo and Han, Dongyoon and Oh, Seong Joon and Chun, Sanghyuk and Choe, Junsuk and Yoo, Youngjoon},
  booktitle={Proceedings of the IEEE/CVF International Conference on Computer Vision},
  pages={6023--6032},
  year={2019}
}

@article{carvalho2023isuog,
  title={ISUOG Practice Guidelines (updated): fetal cardiac screening},
  author={Carvalho, J. S. and Axt-Fliedner, R. and Chaoui, R. and Copel, J. A. and Cuneo, B. F. and others},
  journal={Ultrasound in Obstetrics \& Gynecology},
  volume={61},
  number={6},
  pages={788--803},
  year={2023},
  doi={10.1002/uog.26224}
}

@article{caruana1997multitask,
  title={Multitask Learning},
  author={Caruana, Rich},
  journal={Machine Learning},
  volume={28},
  number={1},
  pages={41--75},
  year={1997},
  doi={10.1023/A:1007379606734}
}

@article{vandenhende2021multi,
  title={Multi-task learning for dense prediction tasks: A survey},
  author={Vandenhende, Simon and Georgoulis, Stamatios and Van Gansbeke, Wouter and Proesmans, Marc and Dai, Dengxin and Van Gool, Luc},
  journal={IEEE Transactions on Pattern Analysis and Machine Intelligence (TPAMI)},
  volume={44},
  number={7},
  pages={3614--3633},
  year={2021},
  publisher={IEEE}
}

@inproceedings{standley2020tasks,
  title={Which tasks should be learned together in multi-task learning?},
  author={Standley, Trevor and Zamir, Amir and Chen, Dawn and Guibas, Leonidas and Malik, Jitendra and Savarese, Silvio},
  booktitle={Proceedings of the IEEE/CVF Conference on Computer Vision and Pattern Recognition (CVPR)},
  pages={10402--10411},
  year={2020}
}

@inproceedings{sohn2020fixmatch,
  title={FixMatch: Simplifying Semi-Supervised Learning with Consistency and Confidence},
  author={Sohn, Kihyuk and Berthelot, David and Li, Chun-Liang and Zhang, Zizhao and Carlini, Nicholas and Cubuk, Ekin D. and Kurakin, Alex and Han, Zhang and Raffel, Colin},
  booktitle={Advances in Neural Information Processing Systems},
  volume={33},
  pages={596--608},
  year={2020}
}

@article{DALBERTI2025103250,
title = {Artificial intelligence-enabled prenatal ultrasound for the detection of fetal cardiac abnormalities: a systematic review and meta-analysis},
journal = {eClinicalMedicine},
volume = {84},
pages = {103250},
year = {2025},
issn = {2589-5370},
doi = {https://doi.org/10.1016/j.eclinm.2025.103250},
url = {https://www.sciencedirect.com/science/article/pii/S2589537025001828},
author = {Elena D'Alberti and Olga Patey and Carolyn Smith and Bojana {\v S}alovi{\'c} and Netzahualcoyotl Hernandez-Cruz and J. Alison Noble and Aris T. Papageorghiou},
}

@inproceedings{sajjadi2016regularization,
  title={Regularization with Stochastic Transformations and Perturbations for Deep Semi-Supervised Learning},
  author={Sajjadi, Mehdi and Javanmardi, Mehran and Tasdizen, Tolga},
  booktitle={Advances in Neural Information Processing Systems},
  year={2016}
}

@misc{fetus2026challenge,
  author = {{FETUS Challenge Organizers}},
  title = {{FETUS 2026} Challenge: Dataset and Evaluation Protocol},
  year = {2026},
  url = {https://github.com/Cola-shao/FETUS-Challenge-ISBI2026}
}

@inproceedings{huang2026grounding,
  title={Grounding Before Reporting: Local-to-Global Decoupled Learning for Medical Vision-Language Models},
  author={Huang, Wenzheng and Yuan, Jiachen and Wang, Qiujin and Ye, Zihan and Fazi, Camilla and Fontanella, Federica and Hernandez-Cruz, Netzahualcoyotl},
  booktitle={Advanced Intelligent Computing Technology and Applications},
  series={Communications in Computer and Information Science},
  volume={3035},
  pages={291--302},
  year={2026},
  publisher={Springer Nature Singapore},
  doi={10.1007/978-981-92-3538-4_25}
}

@inproceedings{yuan2026dcsmamba,
  title={{DCS-Mamba}: Linear-Complexity Spatiotemporal Modeling with Semantic Modulation for High-Resolution Remote Sensing},
  author={Yuan, Jiachen and Huang, Wenzheng and Huang, Yihan and Ye, Zihan and Shi, Yanqin and Yang, Xianyi and Xin, Ning and Hasan, Md Maruf},
  booktitle={Advanced Intelligent Computing Technology and Applications},
  series={Lecture Notes in Computer Science},
  volume={16644},
  pages={460--471},
  year={2026},
  publisher={Springer Nature Singapore},
  doi={10.1007/978-981-92-3384-7_39}
}

@article{yu2025multitask,
  author = {Yu, Jun and Liu, Xiaokang and Luo, Chongliang
            and Huang, Jin and Zhou, Rong and Liu, Yixin
            and Hu, Jie and Chen, Jianmin and Zhang, Ke
            and Zhang, Dazheng and Shen, Yishan
            and Adhikarla, Eashan and Dai, Yutong
            and Zhang, Kai and Kong, Zhaoming
            and Ye, Wenxuan and Yin, Yilong
            and Namboodiri, Vinod and Davison, Brian
            and Moore, Jason and Chen, Yong},
  title = {Multitask Learning 1997--2024: Part {I} Fundamentals},
  journal = {Harvard Data Science Review},
  volume = {7},
  number = {3},
  year = {2025},
  doi = {10.1162/99608f92.462f48a2},
  url = {https://hdsr.mitpress.mit.edu/pub/7fcc3jhv/release/2}
}

@inproceedings{agiza2024mtlora,
  author = {Agiza, Ahmed and Neseem, Marina and Reda, Sherief},
  title = {{MTLoRA}: Low-Rank Adaptation Approach for Efficient
           Multi-Task Learning},
  booktitle = {Proceedings of the IEEE/CVF Conference on
               Computer Vision and Pattern Recognition},
  pages = {16196--16205},
  month = jun,
  year = {2024},
  url = {https://openaccess.thecvf.com/content/CVPR2024/html/Agiza_MTLoRA_Low-Rank_Adaptation_Approach_for_Efficient_Multi-Task_Learning_CVPR_2024_paper.html}
}

@inproceedings{mantri2025ditask,
  author = {Mantri, Krishna Sri Ipsit
            and Sch{\"o}nlieb, Carola-Bibiane
            and Ribeiro, Bruno
            and Baskin, Chaim
            and Eliasof, Moshe},
  title = {{DiTASK}: Multi-Task Fine-Tuning with
           Diffeomorphic Transformations},
  booktitle = {Proceedings of the IEEE/CVF Conference on
               Computer Vision and Pattern Recognition},
  pages = {25218--25229},
  month = jun,
  year = {2025},
  url = {https://openaccess.thecvf.com/content/CVPR2025/html/Mantri_DiTASK_Multi-Task_Fine-Tuning_with_Diffeomorphic_Transformations_CVPR_2025_paper.html}
}

@misc{Stoean2022,
author = "Ruxandra Stoean and Dominic Iliescu and Catalin Stoean and Ciprian Patru and Rodica Nagy",
title = "{Second Trimester Fetal Echocardiography Data Set for Image Segmentation}",
year = "2022",
month = sep,
url = "https://doi.org/10.6084/m9.figshare.21215597.v1",
doi = "10.6084/m9.figshare.21215597.v1"
}

\vspace{\baselineskip} 

{
	\fontsize{8pt}{9.6pt}\selectfont
	\noindent
	Copyright \copyright\ 2026 by the authors. This is an open access article distributed under the Creative Commons Attribution License which permits unrestricted use, distribution, and reproduction in any medium, provided the original work is properly cited
	\href{https://creativecommons.org/licenses/by/4.0/}
	{\underline{(CC BY 4.0)}}.
	\par
}

\end{document}